\documentclass[letterpaper]{article}
\usepackage{aaai2027}
\usepackage[hyphens]{url}
\usepackage{graphicx}
\usepackage{natbib}
\usepackage{caption}
\usepackage{booktabs}
\usepackage{amsmath}
\usepackage{amssymb}

\title{From Motion Space to Perception Space: Rendering-Domain Reinforcement Learning for Text-to-Motion Generation}
\author{
    Xinhao Cai,
    Minghang Zheng,
    Xuanlin Ren,
    Qianqian Tang,
    Yang Liu\corresponding
}
\affiliations{
    Wangxuan Institute of Computer Technology, Peking University\\
    \{xinhao.cai, rxl\}@stu.pku.edu.cn, \{minghang, yangliu\}@pku.edu.cn, qianqian.tang@whu.edu.cn
}

\begin{document}

\maketitle

\begin{abstract}
Human motion generation aims to synthesize motions that are both physically natural and consistent with textual conditions. Although recent diffusion-based approaches achieve promising results, their objectives are mainly defined in the 3D motion space through reconstruction or distribution matching, providing only indirect supervision that may be misaligned with the perceptual quality of rendered motions. In this work, we propose a perception-guided post-training framework that optimizes motion generation through perceptual feedback from rendered videos. Given a generated motion sequence, we render it into a video and leverage video models with rich visual priors to evaluate motion quality beyond local pose- or frame-level criteria. We further introduce a perception-space reward that integrates physical plausibility, temporal coherence, visual realism, and text--motion consistency, providing comprehensive feedback for refining the generation policy. Motivated by the same gap between motion-space proximity and visual perception, we also design rendering-aware metrics that complement conventional motion-space evaluation and better align with human judgments of individual samples. By bridging 3D motion synthesis and video-based perceptual assessment, our framework enables more realistic, coherent, and semantically aligned human motion generation. Quantitative and qualitative results demonstrate the effectiveness of our method across multiple motion generation models.
\end{abstract}

\begin{links}
    \link{Code}{https://github.com/oceanflowlab/MotionToPerception}
\end{links}

\section{Introduction}

Text-conditioned human motion generation aims to synthesize realistic and diverse human movements that faithfully follow natural-language descriptions.
Recent methods have enabled promising applications in digital humans, animation, virtual reality, and embodied content creation.
However, generating motions that are simultaneously physically plausible, temporally coherent, visually realistic, and semantically consistent with the input text remains a fundamental challenge.

\begin{figure*}[t]
\centering
\includegraphics[width=0.9\textwidth]{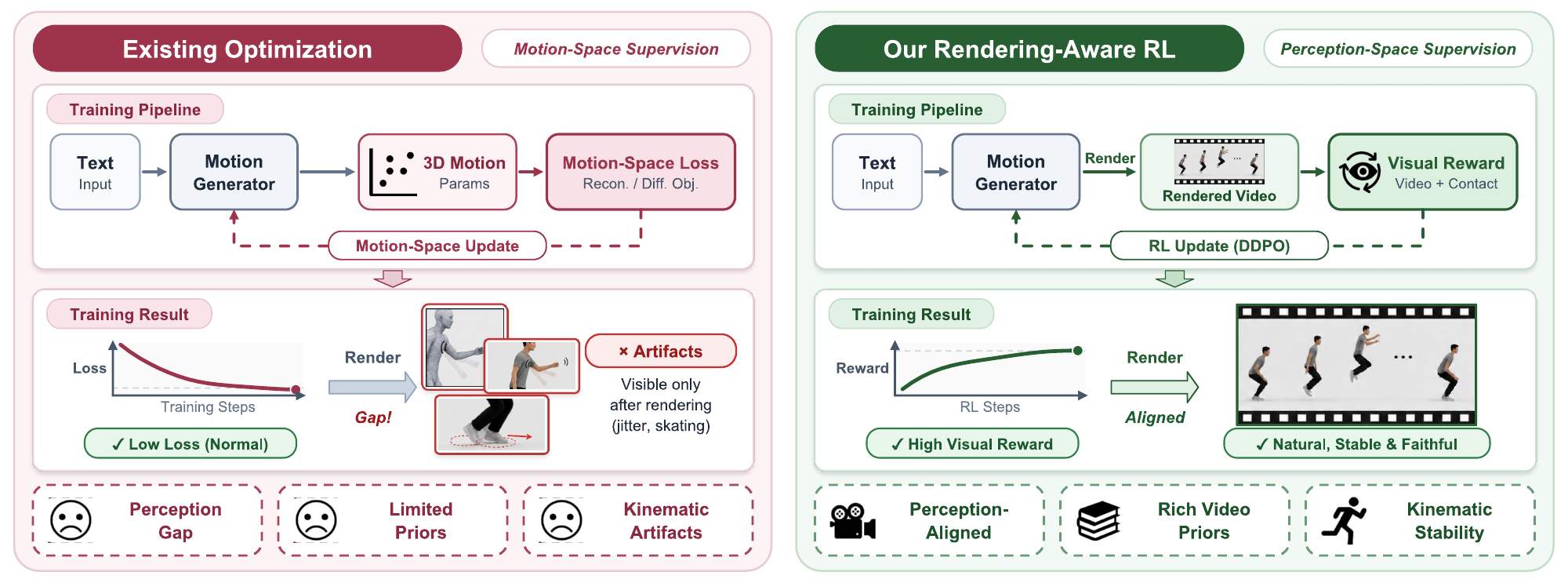}
\caption{\label{fig1}Comparison between conventional motion-space optimization and our rendering-aware optimization. By evaluating rendered motion videos, our approach leverages broad visual priors from video models to better align motion optimization with human visual perception and improve perceptual motion quality.}
\end{figure*}

A key limitation of existing methods lies in how motion quality is optimized. As shown in Fig.~\ref{fig1}, most approaches define training objectives directly in the \textbf{3D motion space}, relying on reconstruction losses, diffusion objectives, distribution matching, or pose-level constraints. While effective for modeling motion statistics, these objectives provide only indirect supervision for the final perceptual outcome after rendering. Small deviations in joint configurations, body dynamics, or temporal transitions may be numerically minor in motion space but become visually apparent as unnatural movements, unstable dynamics, or implausible transitions. At the individual-sample level, representative motion-space metrics exhibit correlations of at most only $0.036$ with human-rated faithfulness and $0.042$ with human-rated naturalness. We attribute this discrepancy to the fact that similarity to ground-truth motions in a learned motion representation does not necessarily translate into better visual perception. This reveals a fundamental gap between \textbf{motion-space proximity} and \textbf{visual perceptual quality}.

We argue that the rendered visual domain provides a more direct and perceptually aligned supervision space for human motion generation. Once a motion is rendered into a video, its quality can be assessed holistically by considering body configuration, spatial dynamics, temporal evolution, and semantic behavior simultaneously. Moreover, recent advances in text-to-video generation~\cite{xie2025t2vsurvey} have equipped large-scale video models with rich visual and temporal priors, enabling them to provide holistic feedback on the naturalness of rendered motion and its compatibility with language descriptions. At the same time, as noted in studies of fine-grained multimodal perception~\cite{peng2026fgmllm}, global visual priors alone often overlook subtle local spatial--temporal artifacts, motivating us to complement such high-level perceptual feedback with explicit rendering-grounded regularizers for temporal smoothness and foot--ground stability. Together, these signals offer supervision that is difficult to obtain from conventional motion-space objectives alone, offering a promising direction to bridge the gap between numerical motion optimization and perceptually convincing generation.

Based on this insight, we propose to \textbf{shift human motion generation from optimizing ``what the motion parameters are'' to optimizing ``how the motion is perceived''}, by introducing a \textbf{perception-guided post-training framework} that directly optimizes human motion generation using perceptual feedback from rendered videos. Specifically, a generated motion sequence is decoded, rendered into a video, and evaluated by video-based perceptual reward models to refine the motion generator. Unlike prior step-level reinforcement learning approaches for motion diffusion that assign intermediate rewards to individual denoising steps, video-based evaluators are non-differentiable with respect to the motion generator and require a complete rendered motion sequence for reliable assessment. We therefore treat the sequence-level perceptual score as a single terminal reward applied to the completed denoising process, optimizing the motion diffusion policy without repeatedly decoding, rendering, and evaluating intermediate denoising states.

To comprehensively characterize motion quality, we further introduce a \textbf{perception-space reward} that unifies holistic video-prior rewards with fine-grained kinematic regularizers across four complementary signals: visual naturalness and text--motion compatibility assessed via a frozen pretrained video diffusion prior, together with rendering-grounded temporal regularization that penalizes high-frequency landmark jitter and contact-stability regularization that penalizes horizontal foot--ground sliding. By jointly optimizing these perception-space criteria, our framework guides motion generators toward sequences that are not only statistically valid in 3D motion space but also visually natural, semantically faithful, and physically plausible once rendered.

The rendering perspective also motivates a reconsideration of motion evaluation. To complement conventional motion-space benchmarks, we introduce \textbf{rendering-aware evaluation metrics} that explicitly measure foot-skating behavior, rendered-video naturalness (Vid-Nat), and video-text consistency (Vid-Txt).
Our human-correlation study shows that these metrics align substantially better with sample-level perceptual judgments: the absolute correlation with human-rated faithfulness increases from $0.036$ for the strongest conventional metric to $0.576$ for Vid-Txt, while that with human-rated naturalness increases from $0.042$ to $0.315$ for Vid-Nat. Meanwhile, these metrics retain strong model-level correlations, indicating that rendering-aware evaluation provides a more perceptually grounded complement to existing motion-space benchmarks.

In summary, our contributions are:

\begin{itemize}
\item We propose a \textbf{perception-guided post-training framework} that optimizes human motion generation using terminal perceptual feedback from complete rendered videos rather than intermediate motion-space surrogates.
\item We introduce a \textbf{perception-space reward} that integrates frozen video-diffusion priors for visual naturalness and text--motion compatibility with fine-grained kinematic regularization for temporal smoothness and contact stability.
\item We develop \textbf{rendering-aware evaluation metrics} for sample-level perceptual assessment, complementing conventional motion-space metrics.
\item Extensive experiments demonstrate that our framework consistently improves perceptual and physical motion quality across multiple text-to-motion generators.
\end{itemize}

\section{Related Works}
\subsection{Text-conditioned Human Motion Generation}

Text-conditioned motion generation has progressed from sequence-based, variational, and attention-based models~\cite{ahuja2019language2pose,petrovich2022temos,motionclip,att} to diffusion-based approaches that substantially improve motion quality and text alignment~\cite{zhang2024motiondiffuse,tevet2023mdm,maa,fg}. Recent methods further explore discrete motion representations~\cite{t2mgpt,momask}, retrieval augmentation~\cite{remodiffuse}, fine-grained controllability and generative priors~\cite{actasyou,priormdm,finex,consistency,motionllm}, and structure-aware modeling~\cite{salad}. For example, MLD~\cite{chen2023mld} performs efficient generation in a compact latent space, while SALAD~\cite{salad} explicitly models skeletal and temporal structures. Beyond single-person text-to-motion, synthesizing visually convincing and physically coherent human movements has also been explored in interactive 3D human--object motion generation~\cite{li2024chois,cai2025interactmove}, music-conditioned dance generation~\cite{tseng2023edge,cai2026atomicdance}, and neural rendering or skinning-based character animation~\cite{xu2025psanerf,yin2026pis}. Unlike these methods, which mainly improve model architectures, animation representations, or motion-space objectives, our work does not redesign the motion generator, but uses feedback from rendered videos to optimize its final visual outcomes.

\subsection{Reinforcement Learning for Motion Generation}

Reinforcement learning and reward-based post-training have been used to refine motion generators according to physical, semantic, and perceptual objectives that are difficult to express using standard denoising losses~\cite{reindiffuse,motionpercept,tan2025easytune,Girolamo_2026_WACV,tan2026motionrftunifiedreinforcementfinetuning}.
Existing rewards are typically derived from motion-space critics or representations~\cite{motionpercept,tan2026motionrftunifiedreinforcementfinetuning}, explicit kinematic or physical criteria~\cite{reindiffuse}, simulator-based physical feedback~\cite{yue2025rlphysicalfeedbackaligning}, or motion-language retrieval models~\cite{Girolamo_2026_WACV}.
Consequently, they provide limited direct supervision on how the generated motion appears after being rendered as a complete human video. Meanwhile, leveraging video priors, multimodal evaluators, or reinforcement post-training to align visual dynamics and assess execution quality has shown promise in zero-shot video motion transfer~\cite{yatim2024dmt,gao2025conmo}, video temporal grounding~\cite{wang2025timer1,zheng2026taro}, multimodal action quality assessment~\cite{du2026formation}, and human-aligned visual evaluation metrics~\cite{he2024videoscore}. For example, TFVTG~\cite{zheng2024tfvtg} uses pretrained vision--language models to score static states and dynamic transitions separately when matching video segments to a text query. Drawing inspiration from these visual-domain advances, our method evaluates the final rendered motion sequence using video priors complemented by explicit temporal and contact regularization, and optimizes the complete denoising trajectory through rendering-guided reinforcement learning.

\section{Method}
\label{sec:method}

\subsection{Overview}
\label{sec:method_overview}

\begin{figure*}[t]
\centering
\includegraphics[width=0.93\textwidth]{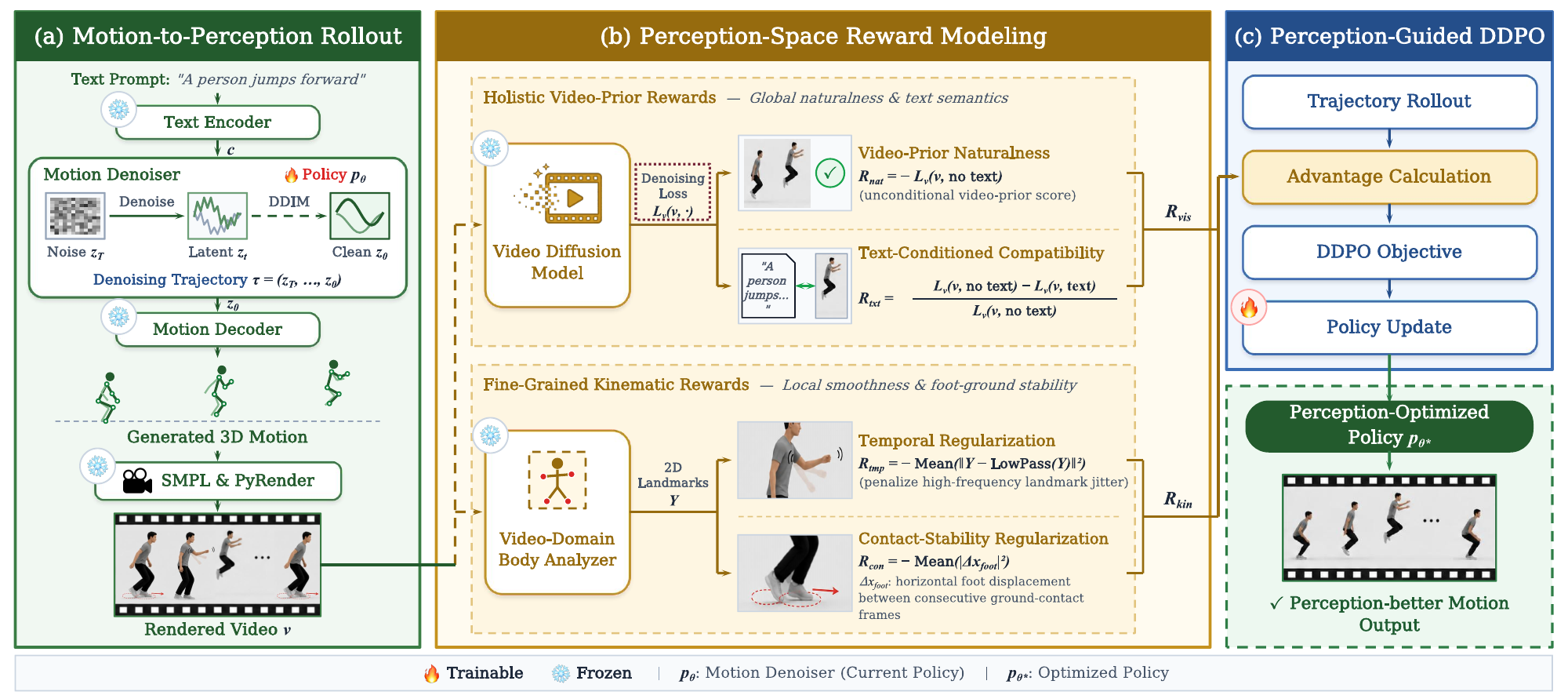}
\caption{Perception-guided post-training for text-to-motion generation.
(a)~We generate a 3D motion from a text prompt and render it once.
(b)~A frozen video model scores the action as a whole (\(R_{\mathrm{vis}}\)), while body landmarks reveal jitter and foot drift (\(R_{\mathrm{kin}}\)).
(c)~We combine both scores into a single reward to update the motion denoiser while keeping the pretrained model as a fixed reference.}
\label{fig2}
\end{figure*}

We introduce a perception-guided post-training framework that optimizes a pretrained latent motion diffusion model directly in the visual domain where generated motions are ultimately perceived (Fig.~\ref{fig2}). Given a text description \(c\), our pipeline proceeds in three stages:
\textbf{(a) Motion-to-Perception Rollout}, which samples a complete reverse denoising trajectory from a pretrained motion diffusion model, decodes its final latent into a 3D motion sequence, and renders the sequence into an RGB video under fixed viewing and appearance conditions;
\textbf{(b) Perception-Space Reward Modeling}, which evaluates the rendered video through two complementary branches: a frozen video diffusion model yields holistic video-prior rewards (\(R_{\mathrm{vis}}\)), where its unconditional denoising error serves as a proxy for motion naturalness and the relative error reduction when conditioned on the text description measures text--motion compatibility, while a video-domain body analyzer tracks 2D body landmarks to provide fine-grained kinematic rewards (\(R_{\mathrm{kin}}\)) that penalize short-term jitter and foot drift during estimated ground contact; and
\textbf{(c) Perception-Guided DDPO}, which combines these scores into a single terminal reward and updates the motion denoiser via Denoising Diffusion Policy Optimization (DDPO)~\cite{ddpo}. Because the renderer and perceptual evaluators are non-differentiable and require a complete rendered video for reliable assessment, each denoising trajectory is decoded and rendered only once at the end, and policy optimization requires no gradient backpropagation through the renderer or evaluators.

\subsection{Motion-to-Perception Rollout}
\label{sec:rollout}

Given a text prompt \(c\), we sample multiple motions from a pretrained text-to-motion diffusion model and render each into a video. Each rollout pairs the rendered video with its denoising trajectory for subsequent reward evaluation and policy optimization (Fig.~\ref{fig2}(a)).

\subsubsection{Latent Motion Denoiser}
\label{sec:latent_policy}

Starting from Gaussian noise \(\mathbf{z}_T\sim\mathcal{N}(\mathbf{0},\mathbf{I})\), the motion denoiser with trainable weights \(\theta\) iteratively refines the motion latent \(\mathbf{z}_t\) over \(T\) steps, conditioned on the embedding of \(c\) from a fixed text encoder. At each step \(t\), a stochastic DDIM sampler~\cite{ddim} produces \(\mathbf{z}_{t-1}\) from the denoiser's prediction.

We denote the sampling policy by \(p_\theta(\mathbf{z}_{t-1}\mid\mathbf{z}_t,c)\) and the denoising trajectory by \(\tau=(\mathbf{z}_T,\ldots,\mathbf{z}_0)\). The fixed motion VAE decoder \(\mathcal{D}_m\) maps the final clean latent \(\mathbf{z}_0\) to a 3D motion sequence
$\hat{\mathbf{m}}=\mathcal{D}_m(\mathbf{z}_0)\in\mathbb{R}^{L\times D},$
where \(L\) is the number of frames and \(D\) the number of pose features per frame.

\subsubsection{Motion Rendering}
\label{sec:rendering_feedback}

We decode \(\hat{\mathbf{m}}\) into per-frame
pose parameters for the SMPL
model~\cite{loper2015smpl}. Given these parameters and fixed
body shape coefficients, SMPL outputs the 3D vertex positions
of a posed body mesh for each frame. We then add clothing
and texture to the meshes for rendering.
To isolate motion-related visual variations, we fix body shape, clothing, background, lighting, and viewing direction across clips. We determine the camera framing from each sequence's spatial extent and keep it fixed throughout the clip to avoid apparent foot sliding induced by camera motion. PyRender rasterizes the meshes into an RGB video \(\mathbf{v}\in[0,1]^{3\times L\times H\times W}\), where \(H\) and \(W\) denote image height and width, respectively.

\subsection{Perception-Space Reward Modeling}
\label{sec:reward}

Judging whether a jump unfolds naturally requires seeing the whole sequence, whereas a slipping heel or brief tremor spans only a few pixels and frames and can have little influence on a clip-wide score. We therefore pair holistic video-prior rewards \(R_{\mathrm{vis}}\)---combining naturalness \(R_{\mathrm{nat}}\) and text compatibility \(R_{\mathrm{txt}}\)---with fine-grained kinematic rewards \(R_{\mathrm{kin}}\) that penalize landmark jitter \(R_{\mathrm{tmp}}\) and foot drift during support \(R_{\mathrm{con}}\) (Fig.~\ref{fig2}(b)). Given nonnegative balancing weights \(\lambda_{\mathrm{nat}},\lambda_{\mathrm{txt}},\lambda_{\mathrm{tmp}},\lambda_{\mathrm{con}}\), the total reward for trajectory \(\tau\) is
\begin{equation}
R(\tau,c)
= \underbrace{\lambda_{\mathrm{nat}} R_{\mathrm{nat}}
             + \lambda_{\mathrm{txt}} R_{\mathrm{txt}}}_{R_{\mathrm{vis}}}
+ \underbrace{\lambda_{\mathrm{tmp}} R_{\mathrm{tmp}}
             + \lambda_{\mathrm{con}} R_{\mathrm{con}}}_{R_{\mathrm{kin}}}.
\label{eq:combined_reward}
\end{equation}

\subsubsection{Holistic Video-Prior Rewards}

A person standing still can look visually natural even when the prompt asks for a jump. To separate visual plausibility from prompt agreement, we evaluate each clip with a single frozen pretrained video diffusion model~\cite{yang2024cogvideox}, under two text inputs: an empty prompt \(\varnothing\) (\emph{unconditional}) and a templated prompt \(\tilde c\) (\emph{conditional}) that places \(c\) into a fixed description specifying a full-body view, a static camera, and a plain background. We use \(c'\) to denote either
\(\varnothing\) or \(\tilde c\).
By adding a known amount of noise to a rendered clip, we can evaluate how accurately the video model recovers the underlying visual signal. For computational efficiency, we subsample \(\mathbf{v}\) to two frames per second to obtain \(\mathbf{v}_s\) and encode it once with the video diffusion model's fixed video VAE, taking the mean of its latent distribution as the clean video latent \(\mathbf{h}_0\). At a sampled noise level \(k\), the model specifies weights \(a_k\) for the clean signal and \(b_k\) for standard Gaussian noise \(\boldsymbol{\xi}\sim\mathcal{N}(\mathbf{0},\mathbf{I})\), with \(a_k^2+b_k^2=1\). The model is trained to predict a linear combination of the clean signal and the added noise. We form the noisy input \(\mathbf{h}_k\) and the prediction target \(\mathbf{q}_k\) as
$\mathbf{h}_k=a_k\mathbf{h}_0+b_k\boldsymbol{\xi},
\mathbf{q}_k=a_k\boldsymbol{\xi}-b_k\mathbf{h}_0.$
Because the clean latent is recovered directly via \(\mathbf{h}_0=a_k\mathbf{h}_k-b_k\mathbf{q}_k\), predicting \(\mathbf{q}_k\) more accurately yields a more accurate recovery of the video signal. Let \(g\) denote the frozen video denoiser and \(N\) the number of elements in \(\mathbf{q}_k\). Given \(\mathbf{h}_k\), \(k\), and \(c'\), the model predicts \(\mathbf{q}_k\), yielding the mean squared denoising loss
\begin{equation}
\mathcal{L}_v(\mathbf{v}_s,c')
= \mathbb{E}_{k,\boldsymbol{\xi}}\!
\left[\frac{1}{N}\left\|g(\mathbf{h}_k,k,c')-\mathbf{q}_k\right\|_2^2\right],
\label{eq:video_prior_loss}
\end{equation}
approximated by averaging over sampled noise levels and noise draws. Within each draw, we reuse the exact same \((\mathbf{h}_k,k,\mathbf{q}_k)\) across both text inputs so that only the prompt varies, defining the \emph{unconditional loss} \(\mathcal{L}_{\mathrm{uncond}}=\mathcal{L}_v(\mathbf{v}_s,\varnothing)\) and the \emph{conditional loss} \(\mathcal{L}_{\mathrm{cond}}=\mathcal{L}_v(\mathbf{v}_s,\tilde c)\).

\noindent\emph{Video-prior naturalness.}
A pretrained video diffusion model learns patterns of appearance and motion from video data. Under controlled rendering conditions, differences in unconditional denoising error may reflect how closely a motion matches these learned patterns. We use the negative unconditional denoising error as a proxy for motion naturalness:
\begin{equation}
R_{\mathrm{nat}}(\mathbf{v}_s)=-\mathcal{L}_{\mathrm{uncond}}.
\label{eq:naturalness_reward}
\end{equation}

\noindent\emph{Text-conditioned compatibility.}
A simple, nearly stationary clip can achieve a low conditional loss \(\mathcal{L}_{\mathrm{cond}}\) even when the prompt adds little information. To isolate the contribution of the description, we measure the fraction of the unconditional error removed by supplying the prompt. Letting \(\varepsilon>0\) denote a small constant that stabilizes divisions here and below, we define
\begin{equation}
R_{\mathrm{txt}}(\mathbf{v}_s,c)=
\frac{\mathcal{L}_{\mathrm{uncond}}-\mathcal{L}_{\mathrm{cond}}}
     {\max\{\mathcal{L}_{\mathrm{uncond}},\varepsilon\}}.
\label{eq:text_compatibility_reward}
\end{equation}
A positive score indicates that conditioning on the description reduces the denoising error, providing evidence of compatibility between the rendered motion and
the description. In the weighted sum, \(R_{\mathrm{nat}}\) rewards low unconditional denoising error, while \(R_{\mathrm{txt}}\) rewards the relative reduction in error when the model is conditioned on the text. The weights \(\lambda_{\mathrm{nat}}\) and \(\lambda_{\mathrm{txt}}\) let us balance these two incentives to jointly optimize motion naturalness and text compatibility.

\subsubsection{Fine-Grained Kinematic Rewards}

Local defects such as a sliding heel occupy only a tiny image region, and subsampling to 2~FPS can also miss rapid frame-to-frame oscillations. We therefore use a fixed video-domain
body analyzer~\cite{bazarevsky2020blazepose} to estimate \(J\) 2D body landmarks in every frame of \(\mathbf{v}\).
For frame \(\ell\in\{1,\ldots,L\}\) and landmark \(j\in\{1,\ldots,J\}\), let \(x_{\ell,j}\) and \(u_{\ell,j}\) denote the horizontal and vertical coordinates normalized by \(W\) and \(H\), respectively. We collect them into \(\mathbf{y}_{\ell,j}=(x_{\ell,j},u_{\ell,j})\) alongside a detection confidence weight \(w_{\ell,j}\in[0,1]\), assigning zero weight to unreliable detections. Both kinematic rewards are computed from the rendered frames independently of the generator's 3D pose representation.

\noindent\emph{Temporal regularization.}
A fast but smooth limb swing creates large frame-to-frame displacements without looking jerky. To measure jitter, we fit a straight line to each landmark's positions over five frames, weighting each observation by its detection confidence. Let \(\mathbf{y}^{\mathrm{lp}}_{\ell,j}\) denote the fitted position at frame \(\ell\). We measure the deviation from this local trend as \(\mathbf{e}_{\ell,j}=\mathbf{y}_{\ell,j}-\mathbf{y}^{\mathrm{lp}}_{\ell,j}\). The temporal reward penalizes the weighted mean squared deviation,
\begin{equation}
R_{\mathrm{tmp}}(\mathbf{v})=
-\frac{\sum_{\ell=1}^{L}\sum_{j=1}^{J}w_{\ell,j}
             \|\mathbf{e}_{\ell,j}\|_2^2}
       {\sum_{\ell=1}^{L}\sum_{j=1}^{J}w_{\ell,j}+\varepsilon}.
\label{eq:temporal_reward}
\end{equation}

\noindent\emph{Contact-stability regularization.}
A foot sliding at constant speed closely follows a straight-line trend and therefore incurs little jitter penalty. To catch foot sliding directly, we first identify when a foot should stay planted: a supporting foot stays close to the ground and moves little vertically. Checking both cues distinguishes ground support from a foot swinging briefly near the ground during a step, while excluding horizontal speed ensures that a sliding foot still registers as planted.
Let \(\mathcal{F}\subset\{1,\ldots,J\}\) index the foot landmarks and \(\Delta t\) denote the time between consecutive frames. For each foot landmark \(j\in\mathcal{F}\) at frame \(\ell\), we measure its distance to the nearest visible ground pixel divided by \(H\) to obtain \(d^{\mathrm{gnd}}_{\ell,j}\), and compute its vertical velocity \(\dot u_{\ell,j}=(u_{\ell,j}-u_{\ell-1,j})/\Delta t\) for \(\ell\ge 2\). Given distance and vertical-speed thresholds \(\delta_h,\delta_v>0\) and the indicator function \(\mathbb{I}[\cdot]\in\{0,1\}\) (1 when its condition holds and 0 otherwise), we set the contact indicator \(m_{\ell,j}=0\) at the first frame (\(\ell=1\)) and whenever either detection in a consecutive pair has zero weight. For valid consecutive pairs (\(w_{\ell-1,j},w_{\ell,j}>0\)), we define
\(m_{\ell,j}=\mathbb{I}[d^{\mathrm{gnd}}_{\ell,j}<\delta_h]\,
           \mathbb{I}[|\dot u_{\ell,j}|<\delta_v].\)
The product \(\tilde m_{\ell,j}=m_{\ell-1,j}m_{\ell,j}\) selects frame pairs in which the foot remains supported across both frames, over which we penalize the mean squared horizontal displacement:
\begin{equation}
R_{\mathrm{con}}(\mathbf{v})=
-\frac{\sum_{\ell=2}^{L}\sum_{j\in\mathcal{F}}\tilde{m}_{\ell,j}
             |x_{\ell,j}-x_{\ell-1,j}|^2}
       {\sum_{\ell=2}^{L}\sum_{j\in\mathcal{F}}\tilde{m}_{\ell,j}+\varepsilon}.
\label{eq:contact_reward}
\end{equation}
Only horizontal drift during detected ground support is penalized, leaving airborne swing phases unconstrained.

\subsection{Perception-Guided DDPO}
\label{sec:policy_optimization}

We follow the DDPO training protocol~\cite{ddpo} (Fig.~\ref{fig2}(c)), using our perception-space reward \(R(\tau,c)\) in Eq.~\eqref{eq:combined_reward} to update the motion denoiser without differentiating through the renderer or evaluators.

However, DDPO measures each update relative to the model that generated the current batch. Because that model changes across iterations, small updates can accumulate and gradually pull the generator away from the natural 3D motion distribution learned during pretraining. Such drift can easily escape detection from a single camera view---for example, a limb can shift along the viewing direction with little change in its 2D image position.
To limit this drift while still improving visual quality, we introduce a \emph{reference penalty} \(\mathcal{L}_{\mathrm{ref}}\). We keep the original denoiser weights \(\theta_0\) fixed throughout training and use the resulting policy \(p_{\theta_0}\) as a reference.

Let \(\mathcal{T}_s\) denote the DDIM steps at which the sampler adds Gaussian noise. At each such step, we compare how likely the current and reference policies are to produce the same next latent. Given \(\mathbf{z}_t\) and \(c\), the current policy assigns the recorded next latent \(\mathbf{z}_{t-1}\) a probability density \(p_\theta(\mathbf{z}_{t-1}\mid\mathbf{z}_t,c)\). We average the squared difference between the two policies' log densities over prompts, trajectories, and steps in \(\mathcal{T}_s\),
\begin{equation}
\mathcal{L}_{\mathrm{ref}}=
\frac{1}{2}\mathbb{E}_{c,\tau,\,t\in\mathcal{T}_s}
\left[\left(\log
\frac{p_\theta(\mathbf{z}_{t-1}\mid\mathbf{z}_t,c)}
     {p_{\theta_0}(\mathbf{z}_{t-1}\mid\mathbf{z}_t,c)}
\right)^2\right].
\label{eq:reference_surrogate}
\end{equation}
Let \(\mathcal{L}_{\mathrm{DDPO}}\) denote the standard DDPO loss computed with our reward. With a weight \(\beta>0\) controlling the strength of the reference penalty, we optimize \(\theta\) by minimizing the combined objective \(\mathcal{L}=\mathcal{L}_{\mathrm{DDPO}}+\beta\mathcal{L}_{\mathrm{ref}}\).

\section{Experiments}

\subsection{Datasets and Evaluation Metrics}
\label{sec:dataset_metrics}

\paragraph{Datasets.}
We evaluate text-to-motion generation on HumanML3D~\cite{Guo_2022_CVPR}, which pairs 3D human motions with natural-language descriptions. For training and evaluation, we render each motion as an RGB video of the same textured character using the framing procedure described in \emph{Motion Rendering}. We evaluate pairwise motion preferences on MotionPercept~\cite{motionpercept}.

\paragraph{Motion metrics.}
Fr\'echet Inception Distance (FID) measures the discrepancy between the distributions of generated and real motions in a pretrained feature space. Lower FID indicates a closer match to the distribution of real motions. R-Precision measures how often the matched description ranks among the top \(K\) candidates for a motion, with \(K\in\{1,2,3\}\). Higher R@1, R@2, and R@3 indicate better text--motion alignment. The human evaluation also includes Multimodal Distance (MM Dist), which measures the distance between motion and text embeddings.

\paragraph{Foot contact and rendered-video metrics.}
We use Foot Skating Rate (FSR) to assess foot stability. Lower scores indicate less sliding. We evaluate the rendered videos with two frozen models distinct from the CogVideoX-2B training prior. Vid-Nat measures naturalness using the unconditional denoising error of Wan2.1~\cite{wan2025}. Vid-Txt measures video--text consistency using the distance between the video and prompt embeddings from InternVideo-1B~\cite{internvideo}. Lower values are better for both video metrics. Using separate evaluation models lets us test whether gains from post-training transfer beyond the video prior that supplies the reward.

\paragraph{Human preference prediction.}
Following the MotionRFT evaluation protocol~\cite{tan2026motionrftunifiedreinforcementfinetuning}, we score both motions in each MotionPercept pair with our perception-space reward. We select the motion with the higher reward and report accuracy, precision, recall, and F1 against human preferences.

\subsection{Quantitative Comparisons}
\label{sec:main_results}

\paragraph{Comparison with post-training methods.}
We first compare our method with existing post-training approaches using the same pretrained MLD~\cite{chen2023mld} model as the initialization.
As shown in Table~\ref{tab:main_comparison}, our method achieves the best R-Precision results across all retrieval settings, demonstrating that rendering-aware reinforcement learning preserves and improves the semantic correspondence between generated motions and input descriptions.
Although MotionRFT obtains a marginally lower FID, our method remains highly competitive in motion-distribution quality.

More importantly, our method substantially outperforms the pretrained model, EasyTune, and MotionRFT on FSR, Vid-Nat, and Vid-Txt.
These improvements show that optimizing only conventional motion-space objectives is insufficient to resolve artifacts that become evident after rendering.
By incorporating multidimensional rendering-aware feedback, our method produces motions with more stable foot contact, better visual naturalness, and stronger rendered-video alignment with the input text.
Its rendering-domain metrics are also close to, or slightly better than, those measured on the ground-truth sequences, indicating that the generated motions exhibit strong perceptual quality under the adopted external evaluators.

\begin{table}[t]
    \centering
    {\small
     \renewcommand{\arraystretch}{1.00}
    \setlength{\tabcolsep}{2.65pt}
    \begin{tabular}{@{}lccccccc@{}}
        \toprule
        Method
        & \shortstack{FID\\$\downarrow$}
        & \shortstack{R@1\\$\uparrow$}
        & \shortstack{R@2\\$\uparrow$}
        & \shortstack{R@3\\$\uparrow$}
        & \shortstack{FSR\\$\downarrow$}
        & \shortstack{Vid-\\Nat$\downarrow$}
        & \shortstack{Vid-\\Txt$\downarrow$} \\
        \midrule
        GT
        & --
        & 0.511
        & 0.703
        & 0.797
        & 0.992
        & 0.571
        & 0.156 \\
        \midrule
        Pre-trained
        & 0.419
        & 0.473
        & 0.663
        & 0.770
        & 1.421
        & 0.951
        & 0.193 \\
        EasyTune
        & 0.132
        & 0.581
        & 0.769
        & 0.855
        & 1.437
        & 0.930
        & 0.189 \\
        MotionRFT
        & \textbf{0.101}
        & \underline{0.593}
        & \underline{0.781}
        & \underline{0.863}
        & \underline{1.305}
        & \underline{0.728}
        & \underline{0.178} \\
        Ours
        & \underline{0.107}
        & \textbf{0.599}
        & \textbf{0.787}
        & \textbf{0.872}
        & \textbf{1.017}
        & \textbf{0.556}
        & \textbf{0.152} \\
        \bottomrule
    \end{tabular}}
    \caption{Post-training from the same pretrained MLD on HumanML3D. GT denotes ground truth. Bold and underlined values indicate the best and second-best generator results, respectively.}
    \label{tab:main_comparison}
\end{table}

\paragraph{Results across motion generators.}
We further apply our method to two different text-to-motion generators, MLD~\cite{chen2023mld} and SALAD~\cite{salad}, to investigate whether the proposed training framework is tied to a particular model architecture.
The results are reported in Table~\ref{tab:cross_baseline}.
Our method consistently improves the two base models on rendering-domain metrics.
For both MLD and SALAD, applying our method clearly reduces FSR and Vid-Nat, demonstrating that the proposed rewards effectively improve foot-contact stability and rendered-video naturalness regardless of the initial generator.
Vid-Txt is also substantially improved, showing that the rendering-aware optimization does not sacrifice conditional consistency.

Our method additionally improves or maintains competitive motion-space performance.
When applied to MLD, it produces substantial gains in both FID and R-Precision.
When applied to the stronger SALAD baseline, our method further improves FID, R@1, and R@2 while maintaining a comparable R@3 result.
In particular, SALAD equipped with our method achieves the strongest overall FID, contact stability, and video naturalness among the evaluated configurations.
These consistent improvements across two substantially different base generators demonstrate that our method serves as a general post-training framework rather than a model-specific modification.

\begin{table}[t]
    \centering
    {
    \small
     \renewcommand{\arraystretch}{1.00}
    \setlength{\tabcolsep}{1.95pt}
    \begin{tabular}{@{}lccccccc@{}}
        \toprule
        Method
        & \shortstack{FID\\$\downarrow$}
        & \shortstack{R@1\\$\uparrow$}
        & \shortstack{R@2\\$\uparrow$}
        & \shortstack{R@3\\$\uparrow$}
        & \shortstack{FSR\\$\downarrow$}
        & \shortstack{Vid-\\Nat$\downarrow$}
        & \shortstack{Vid-\\Txt$\downarrow$} \\
        \midrule
        GT
        & --
        & 0.511
        & 0.703
        & 0.797
        & 0.992
        & 0.571
        & 0.156 \\
        \midrule
        MLD
        & 0.419
        & 0.473
        & 0.663
        & 0.770
        & 1.421
        & 0.951
        & 0.193 \\
        MLD w/ Ours
        & 0.107
        & \underline{0.599}
        & \underline{0.787}
        & \textbf{0.872}
        & \underline{1.017}
        & \underline{0.556}
        & \textbf{0.152} \\
        \midrule
        SALAD
        & \underline{0.076}
        & 0.581
        & 0.769
        & \underline{0.857}
        & 1.132
        & 0.930
        & 0.193 \\
        SALAD w/ Ours
        & \textbf{0.072}
        & \textbf{0.611}
        & \textbf{0.812}
        & 0.855
        & \textbf{0.944}
        & \textbf{0.510}
        & \underline{0.159} \\
        \bottomrule
    \end{tabular}}
    \caption{MLD and SALAD before and after post-training on HumanML3D. Bold and underlined values mark the best and second-best generator results, respectively.}
    \label{tab:cross_baseline}
\end{table}

\paragraph{Human preference prediction on MotionPercept.}
Table~\ref{tab:motionpercept} reports the results on the MotionPercept Benchmark, which evaluates the ability to distinguish perceptually natural motions from motions containing visual or physical artifacts. Our method consistently outperforms MotionCritic and MotionRFT across all evaluation metrics. In particular, the improvements in precision and F1 indicate that our rendering-aware optimization better captures perceptually relevant motion defects while maintaining balanced recognition performance across different samples. These results further demonstrate that the multidimensional rendering-aware reward provides supervision that is closely aligned with human motion perception. By jointly considering rendered naturalness, semantic consistency, temporal coherence, and contact stability, our method produces motions that are more reliably recognized as perceptually plausible, rather than merely improving conventional motion-space distribution metrics.

\begin{table}[t]
\centering
{\small
 \renewcommand{\arraystretch}{1.00}
\setlength{\tabcolsep}{3.5pt}
\begin{tabular}{@{}lcccc@{}}
\toprule
Evaluator & Accuracy $\uparrow$ & Precision $\uparrow$ & Recall $\uparrow$ & F1 $\uparrow$ \\
\midrule
MotionCritic & 85.08 & 84.76 & 85.61 & 85.18 \\
MotionReward & 86.09 & 86.20 & 86.02 & 86.11 \\
Ours         & \textbf{86.48} & \textbf{86.81} & \textbf{86.25} & \textbf{86.53} \\
\bottomrule
\end{tabular}}
\caption{Pairwise preference prediction on MotionPercept (\%). MotionRFT~\cite{tan2026motionrftunifiedreinforcementfinetuning} reports the two baseline results.}
\label{tab:motionpercept}
\end{table}

\begin{table}[t]
\centering
{\small
 \renewcommand{\arraystretch}{1.00}
\setlength{\tabcolsep}{1.6pt}
\begin{tabular}{@{}cccccccccc@{}}
\toprule
$R_{\mathrm{nat}}$ & $R_{\mathrm{txt}}$ & $R_{\mathrm{tmp}}$ & $R_{\mathrm{con}}$ & $\mathcal{L}_{\mathrm{ref}}$ & \shortstack{FID\\$\downarrow$} & \shortstack{R@3\\$\uparrow$} & \shortstack{FSR\\$\downarrow$} & \shortstack{Vid-\\Nat$\downarrow$} & \shortstack{Vid-\\Txt$\downarrow$} \\
\midrule
$\times$ & $\checkmark$ & $\checkmark$ & $\checkmark$ & $\checkmark$ & 0.135 & 0.856 & 1.053 & 0.747 & 0.163 \\
$\checkmark$ & $\times$ & $\checkmark$ & $\checkmark$ & $\checkmark$ & 0.129 & 0.791 & \textbf{1.012} & \textbf{0.552} & 0.195 \\
$\checkmark$ & $\checkmark$ & $\times$ & $\checkmark$ & $\checkmark$ & 0.124 & \underline{0.869} & 1.149 & 0.575 & 0.164 \\
$\checkmark$ & $\checkmark$ & $\checkmark$ & $\times$ & $\checkmark$ & \underline{0.114} & 0.866 & 1.299 & 0.598 & \underline{0.161} \\
$\checkmark$ & $\checkmark$ & $\checkmark$ & $\checkmark$ & $\times$ & 0.224 & 0.805 & 1.105 & 0.692 & 0.184 \\
$\checkmark$ & $\checkmark$ & $\checkmark$ & $\checkmark$ & $\checkmark$ & \textbf{0.107} & \textbf{0.872} & \underline{1.017} & \underline{0.556} & \textbf{0.152} \\
\bottomrule
\end{tabular}}
\caption{Ablations on MLD. The first four columns indicate active rewards and the fifth indicates the reference penalty. Bold and underlined values mark the best and second-best results, respectively.}
\label{tab:reward_ablation}
\end{table}

\subsection{Alignment with Human Perception}
\label{sec:metric_human_alignment}

Conventional metrics such as FID, R-Precision, and MM Dist are widely used in text-to-motion evaluation, but their ability to reflect the perceptual quality of individual motions remains limited~\cite{metric}. We therefore examine whether the proposed rendering-domain metrics better align with human judgments of \emph{faithfulness} and \emph{naturalness}. The evaluation contains 1,400 motion--text pairs collected from four text-to-motion models and the HumanML3D ground truth, with 280 samples from each source. Each sample is rated by three annotators on a five-point scale, and Pearson correlations are computed at both the model and sample levels. FID is a distribution-level metric, it is evaluated only at the model level.

As in Table~\ref{tab:human_metric_alignment}, conventional metrics provide meaningful model-level comparisons but correlate only weakly with human judgments at the sample level. In contrast, the rendering-domain metrics remain consistently aligned with human perception across both evaluation levels. Vid-Txt shows the strongest correspondence with perceived faithfulness and also captures sample-level naturalness effectively, while Vid-Nat is particularly well aligned with model-level naturalness. These results indicate that evaluating rendered videos better captures the semantic and perceptual differences between individual motions. We therefore use Vid-Nat and Vid-Txt as complementary perceptual metrics alongside conventional distributional, semantic, and physical measures.

\begin{table}[t]
\centering
{
\small
 \renewcommand{\arraystretch}{1.00}
\setlength{\tabcolsep}{2.45pt}
\begin{tabular}{@{}lcccc@{}}
\toprule
& \multicolumn{2}{c}{Model level} & \multicolumn{2}{c}{Sample level} \\
\cmidrule(lr){2-3} \cmidrule(lr){4-5}
Metric & Faithfulness & Naturalness & Faithfulness & Naturalness \\
\midrule
FID$\downarrow$ & $-0.714$ & $-0.269$ & -- & -- \\
R-Precision$\uparrow$ & \underline{$0.816$} & $0.756$ & $0.036$ & $0.042$ \\
MM Dist$\downarrow$ & $-0.212$ & $-0.299$ & $0.025$ & $0.014$ \\
Vid-Nat$\downarrow$ & $-0.676$ & $\mathbf{-0.841}$ & \underline{$-0.394$} & \underline{$-0.315$} \\
Vid-Txt$\downarrow$ & $\mathbf{-0.892}$ & \underline{$-0.813$} & $\mathbf{-0.576}$ & $\mathbf{-0.343}$ \\
\bottomrule
\end{tabular}}
\caption{Pearson correlations with human ratings. The first three rows report results from prior work~\cite{metric}. Bold and underlined values indicate the best two.}
\label{tab:human_metric_alignment}
\end{table}

\begin{figure}[!t]
\centering
\begin{minipage}{0.45\textwidth}
\centering
\makebox[0.5\linewidth]{ MotionRFT}\makebox[0.5\linewidth]{ Ours}\par
\includegraphics[width=\linewidth]{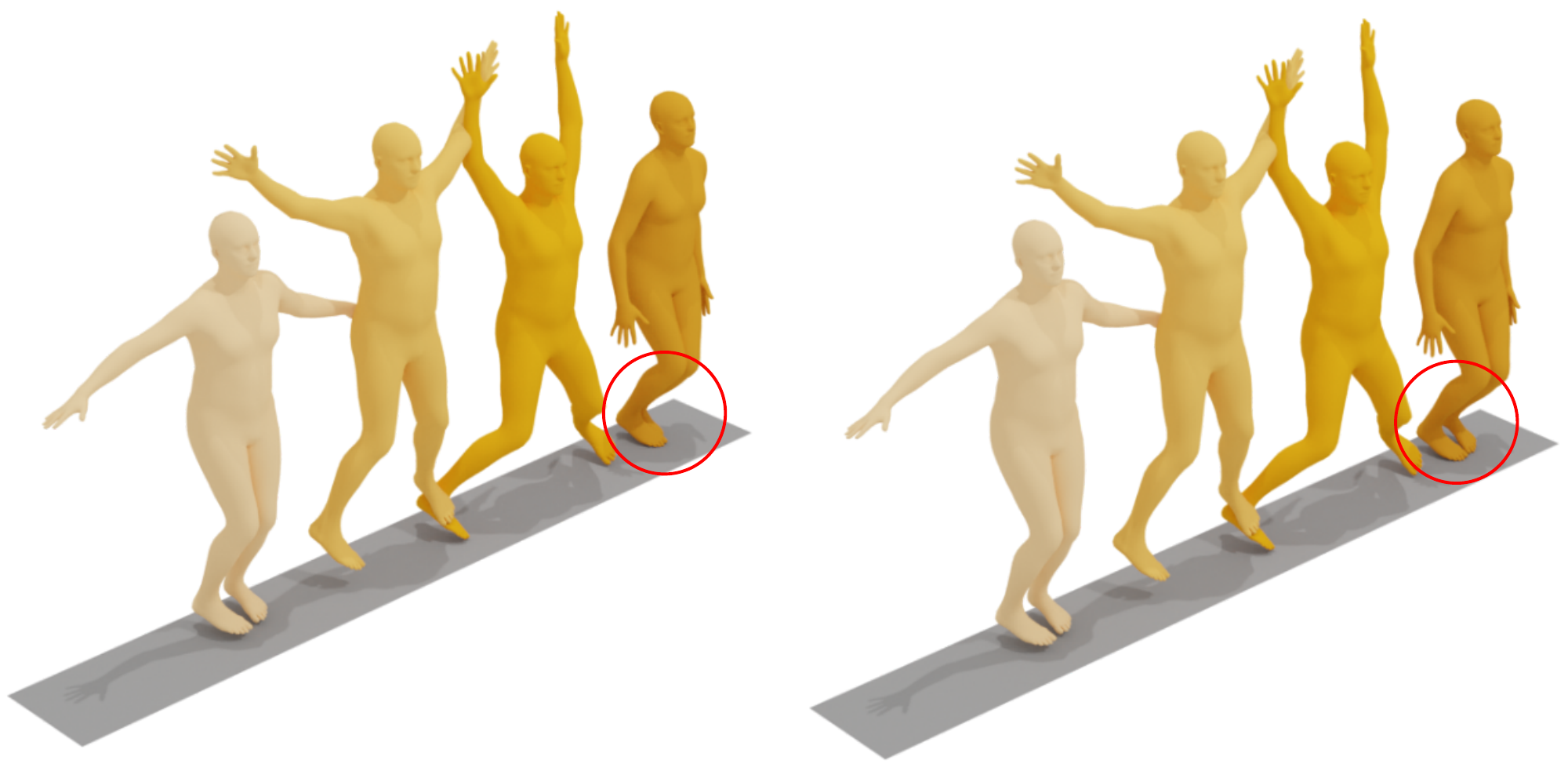}
\end{minipage}
\caption{Qualitative comparison for the prompt \emph{``A person does jumping jacks.''} The circles highlight foot placement as the legs come together.}
\label{fig:vis2}
\end{figure}

\subsection{Ablation Study}
\label{sec:ablation}

Table~\ref{tab:reward_ablation} investigates the contribution of each reward component and the regularization term in our method. 1)~Removing the naturalness reward $\mathcal{R}_{\mathrm{nat}}$ leads to a clear deterioration in Vid-Nat, demonstrating that feedback from the video prior is essential for improving the perceptual realism of rendered motions. 2)~Excluding the text-alignment reward $\mathcal{R}_{\mathrm{txt}}$ causes the most pronounced degradation in both R@3 and Vid-Txt, confirming its central role in maintaining semantic consistency between the generated motion and the input description. 3)~The temporal reward $\mathcal{R}_{\mathrm{tmp}}$ and contact reward $\mathcal{R}_{\mathrm{con}}$ primarily contribute to motion stability and physical plausibility. In particular, removing $\mathcal{R}_{\mathrm{con}}$ results in the largest increase in FSR, indicating that contact-aware supervision effectively suppresses foot skating. The absence of $\mathcal{R}_{\mathrm{tmp}}$ also degrades FSR and several rendering-aware metrics, suggesting that temporal smoothness complements rendering-domain feedback by reducing unstable motion dynamics. Moreover, removing the regularization term $\mathcal{L}$ substantially worsens FID and consistently degrades the other metrics, showing that it is important for stabilizing reinforcement learning and preventing excessive deviation from the pretrained motion distribution.

Overall, the complete model achieves the best FID, R@3, and Vid-Txt while remaining highly competitive in FSR and Vid-Nat. Although removing individual components occasionally yields a marginal improvement on a single metric, these variants exhibit clear degradation in other aspects. These results demonstrate that the proposed components are complementary and that their combination provides the most balanced improvement in motion quality, text alignment, rendering naturalness, and physical plausibility.

\subsection{Qualitative Results}

Figure~\ref{fig:vis2} compares the closing phase of a jumping jack. In the highlighted frame, the feet overlap in the MotionRFT rendering. Our rendering shows the feet side by side as the legs come together. The main difference is localized to the feet even though both sequences depict the requested action, illustrating the distinction between recognizing an action and assessing its execution.

\section{Conclusion}

In this work, we present a perception-guided post-training framework for text-conditioned human motion generation. By introducing perception-space rewards, our method directly optimizes visual realism, semantic consistency, temporal coherence, and physical plausibility. Experiments across different baselines demonstrate consistent improvements in both motion-domain and rendering-aware metrics.

\section*{Acknowledgments}
This work was supported by the
grants from the Beijing Nova Program and Beijing Natural Science Foundation 4252040 and National Natural Science Foundation of China 62372014.

\bibliography{aaai2027}

\end{document}